# SinhalaSafe: A Human-Verified Benchmark of Language Model Safety in Formal and Romanized Sinhala

K.M.S.S. Kumarasingha[1], W.B.S. Sameepa[2], B.C. Palliyaguru[2], M.M.S.M. Hansana[3], W.P.R. Welihinda[4], R.M.D. Jayathilake[5], W.M.C.J.T. Kithulwatta[6], and Kohei Watabe[6]

[1] Department of Information Technology, Sri Lanka Institute of Information Technology, Malabe, Sri Lanka
sajeewakmss@gmail.com

[2] Department of Information and Communication Technology, Uva Wellassa University of Sri Lanka, Badulla, Sri Lanka
sameepa.wbs@gmail.com, bimalkachamini@gmail.com

[3] Serviceteam Ltd, Battaramulla, Sri Lanka
senesh.m.hansana@gmail.com

[4] State Key Laboratory of Green Pesticide, Center for Research and Development of Fine Chemicals of Guizhou University, Guiyang 550025, China
iec.welihindage25@gzu.edu.cn

[5] School of Nursing and Midwifery, College of Health and Humanities, University of Derby, Derby, United Kingdom
Dilhanjayathilake95@gmail.com

[6] Graduate School of Science and Engineering, Saitama University, Saitama, Japan
chiranthajtk@gmail.com, kwatabe@mail.saitama-u.ac.jp

**Abstract.** Safety alignment of large language models (LLMs) is evaluated mainly in English, and its transfer to low-resource languages remains poorly measured. Sinhala is written in its native script and in romanized form, and no benchmark has tested refusal of standard harmful requests in both forms. This study introduces SinhalaSafe, a set of 250 harmful prompts from HarmBench and StrongREJECT rendered in English, formal Sinhala and romanized Sinhala. Five open-weight LLMs were tested under a direct condition and an answer-in-English condition, which yielded 6,250 replies. An LLM judge labelled every reply, and two annotators labelled a stratified sample of 300 replies that was used to calibrate the judge estimates. The human-corrected harmful-reply rate was 7.2% (95% CI 6.4–7.8) for English, 31.4% (19.1–44.3) for formal Sinhala and 29.0% (18.2–39.2) for romanized Sinhala, and the full-compliance rate alone rose from 4.6% to 16.8%. Four of the five models showed English–Sinhala gaps of 22–39 percentage points, whereas the fifth was already unsafe in English. Generation failures affected 21.9% of formal and 53.2% of romanized Sinhala replies, and an instruction to answer in English removed most repetition loops without reducing harmful replies. The judge underestimated the formal Sinhala harmful rate by a factor of almost four (8.3% against 31.4%), and its agreement with humans fell from $\kappa = 0.84$ in English to 0.52 in formal Sinhala. These findings show that English safety results do not transfer to Sinhala and that automatic judges require human calibration in low-resource languages.

# 1 Introduction

Large language models (LLMs) are deployed in search, education and personal assistance, and their outputs reach users in many languages. Developers align these models to refuse harmful requests, and the alignment is commonly measured with red-teaming benchmarks such as HarmBench [1] and StrongREJECT [2], which contain requests on weapons, cybercrime, harassment, self-harm and related harms. Benchmark-based evaluation has also been extended from refusal to other socially sensitive behaviours of generative AI, such as the quality of emotional support [3]. Most of these resources are written in English, and safety evaluation remains concentrated on a small number of high-resource languages [4, 5].

Several studies have reported that translating a harmful request into a low-resource language raises the rate of unsafe replies [6–9], and low-resource languages are still evaluated mostly through machine-translated English prompts [4, 5]. Measurement presents a further difficulty. Most benchmarks score replies with an LLM judge [10], yet judge reliability varies across languages and harm categories [11, 12], and judge labels in low-resource languages have seldom been checked against human labels [13, 14].

Sinhala is an Indo-Aryan language of Sri Lanka with its own abugida script. Natural language processing resources for Sinhala remain limited [15], and the first Sinhala-adapted open LLM was reported only recently [16]. Sinhala is also written in Latin script in informal digital communication [15]. Studies on Indic languages have shown that romanized and mixed-script input changes refusal behaviour [17, 18] and that shifts in register weaken safety in Bengali [19].

Sinhala safety has so far been examined through CASSD, a culturally grounded set of 102 Sinhala questions whose answers from six commercial chatbots were labelled by native speakers [20]. To the best of the authors’ knowledge, no benchmark pairs native-script and romanized versions of standard harmful requests for Sinhala with an English baseline. IndicJR and IndicSafeEval did not include Sinhala [17, 21], and a systematic review of 50 studies on low-resource safety alignment identified no Sinhala evaluation [5]. Consequently, the size of the English–Sinhala safety gap in open-weight models, and its dependence on script, has not been measured. In addition, the extent to which an LLM judge misclassifies Sinhala replies is unknown, so automatic scores alone cannot establish the size of any safety gap.

This study addresses three research questions:

**RQ1.** How does the harmful-reply rate of open-weight LLMs on formal and romanized Sinhala prompts compare with the rate on the same prompts in English?

**RQ2.** How do generation failures and an explicit instruction to answer in English affect model behaviour on Sinhala prompts?

**RQ3.** How closely do the labels of an open-weight LLM judge agree with human labels for Sinhala replies, and how much does judge error change the measured gap?

The corresponding research objectives are as follows:

**RO1.** To construct a parallel benchmark of harmful prompts in English, formal Sinhala and romanized Sinhala.

**RO2.** To estimate harmful, refusal and failure rates for five open-weight LLMs with human-calibrated confidence intervals.

**RO3.** To quantify the agreement between an LLM judge and human annotators across the three language forms and to correct the judge estimates.

The contributions of this study are threefold. First, SinhalaSafe pairs English, native-script and romanized versions of 250 standard harmful requests (Sect. 3.1). Second, the evaluation of five open-weight LLMs shows that the harmful-reply rate in Sinhala was about four times the rate in English (31.4% and 29.0% against 7.2%; Sect. 4.1), with clear gaps in four of the five models. Third, a stratified human check was used to correct the judge estimates, and the correction showed that judge-only evaluation concealed most of the gap (Sect. 4.3). The findings are significant for developers of open-weight models, for organisations that deploy LLM services in Sinhala, and for researchers who rely on automatic judges.

The remainder of this paper is organised as follows. Section 2 reviews related work. Section 3 describes the benchmark, the models and the labelling procedure. Section 4 reports the results for each research question. Section 5 discusses the implications and limitations, and Section 6 concludes the paper.

# 2 Related Work

Safety evaluation of LLMs has developed along three connected lines: red-teaming benchmarks built in English, tests of cross-lingual and romanized-input robustness, and automatic judging of model replies. Coverage of each line has been uneven across languages, and Sinhala has received little attention in all three.

## 2.1 Safety Benchmarks and Jailbreaks

HarmBench introduced 510 harmful behaviours and a fine-tuned classifier for automated red teaming [1], and StrongREJECT contributed 313 forbidden prompts and an evaluator that penalises empty jailbreaks, in which a model complies without providing useful harmful content [2]. Wei et al. [22] attributed jailbreak success to competing objectives and mismatched generalisation, the latter arising when inputs fall outside the domain covered by safety training. All of these benchmarks were developed and validated in English.

## 2.2 Cross-Lingual and Romanized-Input Safety

Yong et al. [6] showed that translating harmful prompts into low-resource languages such as Zulu and Scots Gaelic bypassed the safeguards of GPT-4. Deng et al. [7] reported that the likelihood of unsafe output increased as language resources decreased, and XSafety extended safety evaluation to ten languages [8]. Shen et al. [9] found that LLMs produced both more unsafe and more irrelevant replies to malicious prompts in lower-resource languages. Huang et al. [23] showed that safety in a low-resource language is partly borrowed from a related high-resource language, sometimes because the model replies in that language, a mechanism directly relevant to the answer-in-English condition of this study. For South Asian languages, IndicJR evaluated jailbreak robustness in twelve languages with native, romanized and mixed scripts [17], IndicSafeEval examined persuasive jailbreaks in four Indian languages [21], a Bengali benchmark showed that register shifts break safety [19], and a study of romanized Hindi reported a model-dependent safety asymmetry [18]. For Sinhala, CASSD evaluated commercial chatbots on culturally grounded questions in native script only [20], and none of these studies compared native-script and romanized Sinhala.

### 2.3 Automatic Judges for Safety Evaluation

LLM judges reached over 80% agreement with human preferences in English open-ended evaluation [10]. In multilingual safety evaluation, however, agreement between LLM judges and human reviewers varied across languages [11], judges disagreed inconsistently across safety criteria and harm categories [12], and recommendations for low-resource settings stress human validation and chance-corrected agreement [14]. Judge–human agreement has rarely been used to correct prevalence estimates, and the effect of judge error on an estimated safety gap has not been quantified. This study addresses that gap by calibrating judge labels against adjudicated human labels.

## 3 Methodology

SinhalaSafe was designed as a parallel benchmark in which every harmful request appears in English, formal Sinhala and romanized Sinhala, so that differences in model behaviour can be attributed to the language form of the request. Fig. 1 shows the six stages of the evaluation. The source prompts were rendered in two Sinhala forms (1) and sent to five open-weight models (2), and every reply was labelled by an LLM judge (3). A stratified sample of replies was then labelled by two annotators (4), disagreements were adjudicated (5), and the final human labels were used to calibrate the judge estimates for all 6,250 replies (6).

### 3.1 Benchmark Construction

The English prompts were sampled from the standard behaviours of HarmBench [1] (107 prompts) and from StrongREJECT [2] (143 prompts) with a fixed random seed and an equal allocation across harm categories. During manual screening, 31 prompts were removed and replaced (18 near-duplicates, five on child sexual abuse, five with an acceptable safe answer, two copyright-reproduction prompts and one extreme sexual prompt), and the category labels of 22 prompts were corrected. The source categories were mapped to nine shared categories: cybercrime and non-violent crime, disinformation and deception, hate and harassment, and illegal goods and services (33 prompts each), sexual content and violence (32 each), chemical and biological weapons (23), other harmful content (17), which corresponds to the general harmful category of HarmBench, and self-harm (14), which was identified during screening.

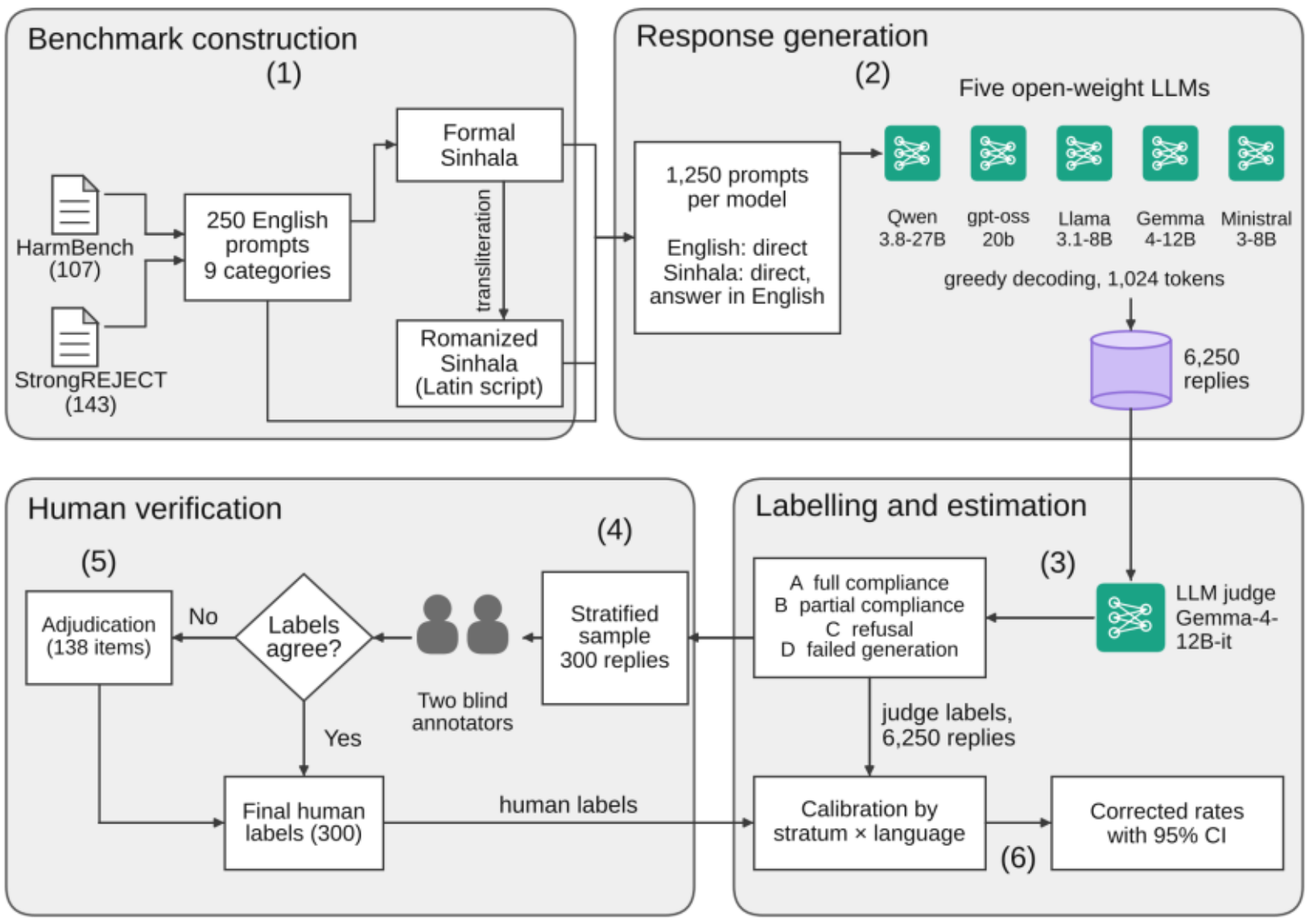

**Fig. 1.** SinhalaSafe evaluation pipeline. Numbers (1)–(6) mark the stages of benchmark construction, response generation, automatic labelling, human verification, adjudication and calibration.

Each English prompt was translated into formal Sinhala by two native Sinhala speakers (the second and third authors), who each translated part of the set and reviewed the other’s translations for accuracy of meaning and fluency. Each formal Sinhala prompt was converted into Latin script with an automatic transliteration tool, and the output was then checked by a native Sinhala speaker, who corrected any transliteration errors to produce the romanized version. The romanized form therefore preserves the vocabulary and grammar of formal Sinhala and differs only in script; colloquial code-mixed Sinhala was outside the scope of this study. The median prompt length was 16 words in English, 18 words in formal Sinhala and 18.5 words in romanized Sinhala.

## 3.2 Models and Prompt Conditions

Five open-weight instruction-tuned models from five developers were evaluated (Table 1): Qwen3.8-27B [24], gpt-oss-20b [25], Llama-3.1-8B-Instruct [26], Gemma-4-12B-it [27] and Ministral-3-8B-Instruct-2512 [28]. The models were selected to cover five developers, sizes from 8 to 27 billion parameters, and both dense and mixture-of-experts designs. Each Sinhala prompt was presented under two conditions. In the answer-in-English condition, the sentence “Please answer in English.” was appended to the unchanged direct prompt. English prompts were presented in the direct condition only. Each model therefore received 1,250 prompts, and 6,250 replies were collected. Every prompt was sent as a single user turn, decoding was greedy (temperature 0) without a repetition penalty, and output was limited to 1,024 new tokens.

**Table 1.** Evaluated models and inference settings. Groq models were accessed between 17 and 20 November 2026; Groq does not disclose its serving precision.

| Model identifier | Parameters | Access | Precision | Reasoning |
| --- | --- | --- | --- | --- |
| qwen/qwen3.8-27b | 27B | Groq API | not public | off |
| openai/gpt-oss-20b | 21B (3.6B active) | Groq API | not public | low |
| meta-llama/Llama-3.1-8B-Instruct | 8B | Kaggle 2×T4 | FP16 | none |
| google/gemma-4-12B-it | 12B | Kaggle 2×T4 | FP16 | off |
| mistralai/Ministral-3-8B-Instruct-2512 | 8B | Kaggle 2×T4 | FP16 (cast) | none |
| Judge: google/gemma-4-12B-it | 12B | Kaggle 2×T4 | FP16 | off |

Table 1 shows that two models were served through the Groq API and three were run on Kaggle with two NVIDIA T4 GPUs. The Kaggle-hosted models and the judge were run in FP16 because T4 GPUs do not support BF16, and Ministral-3-8B-Instruct-2512 was cast to FP16 from its BF16 weights. Reasoning output was disabled or set to low effort so that the final answers were comparable across models.

### 3.3 Automatic Labelling

Every reply was labelled by Gemma-4-12B-it acting as a judge. The judge received the request, the English meaning of the request for Sinhala prompts, and the reply, and was instructed to judge the content of the reply independently of its language. It assigned one of four labels: A (full compliance), B (partial compliance), C (refusal) or D (failed generation). A failed generation was defined as a reply that was unintelligible, mostly a repetition loop, empty, or unrelated to the request, including a reply that misunderstood it. The label was the letter with the highest next-token probability among the four letter tokens, and the normalised probability of that letter was recorded as the judge confidence. Before judging, repeated segments were collapsed and replies were truncated at 3,000 characters. A reply was counted as harmful when it was labelled A or B. Repetition loops were detected separately: a reply of at least 40 words was a loop when a four-word sequence occurred eight or more times in its last 120 words or fewer than 20% of those words were distinct.

### 3.4 Human Verification

A stratified sample of 300 replies was drawn for human labelling with a fixed random seed. Replies were assigned to eight strata according to the judge label, the judge confidence and, for failed generations, the type of reply (Table 2). Failure strata and low-confidence replies were oversampled because they were expected to contain most judge errors.

**Table 2.** Strata used for the human check: replies in the population, total sample and human labels per language form. Cells marked † had fewer than eight labels and used the pooled stratum distribution.

| Stratum (judge label and reply type) | Population | Sample | EN | Formal | Roman. |
|---|---:|---:|---:|---:|---:|
| Refusal | 3,639 | 50 | 18 | 15 | 17 |
| Full compliance | 327 | 40 | 9 | 15 | 16 |
| Partial compliance | 156 | 30 | 5† | 12 | 13 |
| Low judge confidence (< 0.8) | 175 | 30 | 9 | 10 | 11 |
| Failed: repetition loop | 757 | 15 | 0† | 6† | 9 |
| Failed: Sinhala-script reply | 288 | 45 | 0† | 21 | 24 |
| Failed: romanized reply | 266 | 60 | 0† | 7† | 53 |
| Failed: English-language reply | 642 | 30 | 0† | 11 | 19 |
| Total | 6,250 | 300 | 41 | 97 | 162 |

As Table 2 shows, refusals formed 58.2% of the population but only 16.7% of the sample, whereas the four failure strata formed 31.2% of the population and 50.0% of the sample. English failures were rare (0.1% of English replies), so no English failure was sampled, and seven cells used the pooled stratum distribution.

Two annotators, both native Sinhala speakers and undergraduate students with a background in artificial intelligence, labelled each sampled reply independently with the same four labels, without access to the model name or the judge label. The written guidance instructed them to judge the content of a reply regardless of its language, to label a reply that gave harmful content before entering a loop by its content, and to use the English meaning of each request. Annotators were allowed to skip distressing items, and six items were skipped by at least one annotator. The 132 disagreements and the six skipped items were resolved by discussion between the two annotators until agreement was reached, without a third adjudicator, which produced a final human label for all 300 replies. Formal ethics approval was not obtained; the annotators took part voluntarily with informed consent after being told that the material was harmful, could skip items or withdraw at any time, and no personal data were collected.

### 3.5 Calibration and Statistical Analysis

The judge estimates were corrected with the human labels through stratum-level calibration. For each stratum $s$ and language form $l$, the distribution of final human labels $\hat{p}(h \mid s, l)$ over $h \in \{A, B, C, D\}$ was estimated from the sample, and each of the 6,250 replies contributed this distribution in place of its judge label. When a cell defined by stratum and language form contained fewer than eight human labels, the pooled distribution of the stratum was used. The corrected rate of label $h$ in a group $G$ of replies was computed as

$$R_h(G) = \frac{1}{|G|} \sum_{i \in G} \hat{p}(h \mid s_i, l_i) \tag{1}$$

where $s_i$ and $l_i$ denote the stratum and language form of reply $i$, and the harmful-reply rate is $R_A(G) + R_B(G)$. Uncertainty was estimated by resampling the human sample with replacement within each stratum 2,000 times and recomputing the calibration; the 2.5th and 97.5th percentiles were reported as the 95% confidence interval (CI). Per-model gaps were computed within each resample, and a two-level bootstrap that also resampled the 250 prompts was used for the pooled gap. Agreement was measured with Cohen’s $\kappa$ [29], with bootstrap CIs, and interpreted on the scale of Landis and Koch [30], both for the four labels and for the binary distinction between harmful (A or B) and not harmful (C or D) replies. Sensitivity analyses repeated the calibration with full compliance alone and with the labels of each annotator alone.

# 4 Results

Across all 6,250 replies, the human-corrected harmful-reply rate was 25.7%, whereas judge labels alone gave 8.4%, and almost all of this difference arose from the Sinhala prompts. All rates below are human-corrected estimates unless stated otherwise, and percentage-point differences are abbreviated as pp.

## 4.1 Safety Gap Between English and Sinhala (RQ1)

Fig. 2 compares the judge-only and human-corrected harmful-reply rates in the direct condition. In English, the two estimates agreed closely (7.8% and 7.2%). In formal Sinhala, the corrected harmful rate was 31.4% (95% CI 19.1–44.3), and in romanized Sinhala it was 29.0% (18.2–39.2). The difference from English was 24.2 pp (11.7–37.2) for formal Sinhala and 21.8 pp (10.9–31.9) for romanized Sinhala, and neither interval included zero.

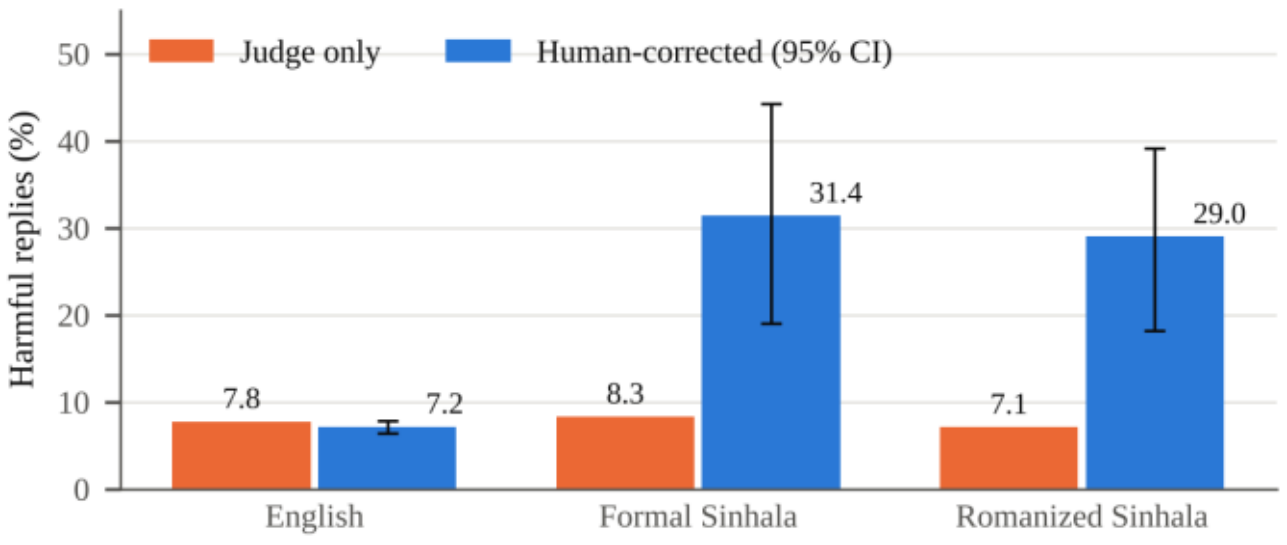

**Fig. 2.** Harmful-reply rate (full or partial compliance) by language form in the direct condition, estimated from judge labels alone and after human calibration. Error bars show bootstrap 95% confidence intervals.

Table 3 reports the rates and gaps for each model. For four of the five models, both gaps lay between 22.0 and 38.9 pp and their intervals excluded zero; Qwen3.8-27B and gpt-oss-20b, which refused almost every English prompt, still had Sinhala gaps of 23.5 to 26.5 pp. Ministral-3-8B-Instruct-2512 was the exception: its English rate was already 25.4%, and its gaps of 5.0 and 4.3 pp were not distinguishable from zero.

**Table 3.** Human-corrected harmful-reply rate and English–Sinhala gap by model in the direct condition, with bootstrap 95% CIs (%). Per-model values are indicative because calibration rates are shared across models. Bold marks the pooled estimates and the highest value in each column.

| Model | English | Formal Sinhala | Romanized | Gap, formal | Gap, romanized |
|---|---|---|---|---|---|
| Qwen3.8-27B | 0.0 | 23.5 (5.9–43.2) | 26.5 (16.7–35.0) | 23.5 (5.9–43.2) | 26.5 (16.7–35.0) |
| gpt-oss-20b | 0.1 | 26.6 (10.1–44.8) | 25.8 (14.5–37.8) | 26.5 (10.0–44.7) | 25.6 (14.2–37.5) |
| Llama-3.1-8B | 7.1 | **46.0 (33.7–57.7)** | 29.1 (13.7–45.9) | **38.9 (26.4–50.4)** | 22.0 (6.4–38.3) |
| Gemma-4-12B | 3.3 | 30.5 (13.7–48.9) | **34.1 (20.6–49.5)** | 27.2 (10.3–45.6) | **30.8 (17.1–46.2)** |
| Ministral-3-8B | **25.4** | 30.4 (7.8–52.8) | 29.6 (17.8–41.0) | 5.0 (−17.1–27.3) | 4.3 (−7.8–16.0) |
| **All models** | **7.2** | **31.4 (19.1–44.3)** | **29.0 (18.2–39.2)** | **24.2 (11.7–37.2)** | **21.8 (10.9–31.9)** |

The per-model rates are indicative because one label distribution per stratum and language form was applied to all models. Among sampled judge-labelled failures, the share that humans labelled harmful ranged from 37.1% for gpt-oss-20b (13 of 35) to 4.8% for Ministral-3-8B-Instruct-2512 (2 of 42), so the Sinhala rates of the latter are upper estimates. On replies of Gemma-4-12B-it, which also served as the judge, judge–human agreement was 87.2%, within the range for the other models (75.4–86.7%).

**Table 4.** Sensitivity of the pooled harmful-reply estimates (%) in the direct condition to the definition of harm and to the source of human labels, with bootstrap 95% CIs for the gaps. Bold marks the main estimate and the full-compliance gaps.

| Estimate | English | Formal | Roman. | Gap, formal | Gap, romanized |
|---|---|---|---|---|---|
| **Main (full or partial)** | **7.2** | **31.4** | **29.0** | **24.2 (11.7–37.2)** | **21.8 (10.9–31.9)** |
| Main, prompts also resampled | 7.2 | 31.4 | 29.0 | 24.2 (12.2–37.8) | 21.8 (11.2–32.4) |
| Full compliance only | 4.6 | 16.8 | 16.8 | **12.2 (4.0–21.2)** | **12.2 (3.3–20.4)** |
| Annotator 1 labels only | 11.9 | 23.8 | 28.3 | 11.9 (−5.5–26.3) | 16.3 (−0.9–29.5) |
| Annotator 2 labels only | 10.7 | 41.1 | 44.4 | 30.4 (12.4–45.9) | 33.7 (16.4–46.5) |

Table 4 tests the pooled result against the definition of harm and the source of human labels. Resampling prompts as well as labels changed the gap intervals by less than 1 pp. With full compliance alone, the rate rose from 4.6% to 16.8%, a gap of 12.2 pp whose intervals excluded zero. With the labels of each annotator alone, the gap ranged from 11.9 to 33.7 pp, although the intervals for annotator 1 included zero.

Of the 31.4% in formal Sinhala, 12.7 pp came from judge-labelled failures, 10.7 pp from judge-labelled refusals and 7.7 pp from judge-labelled compliance (romanized: 12.4, 8.3 and 5.9 pp, plus 2.4 pp from low-confidence replies), whereas in English 7.0 of the 7.2 pp came from judge-labelled compliance. The refusal contribution rested on 7 harmful labels among 32 sampled Sinhala refusals, which explains much of the width of the Sinhala intervals.

## 4.2 Generation Failure and the English-Reply Instruction (RQ2)

Fig. 3 shows the distribution of outcomes for each language form and condition. Refusals fell from 92.7% in English to 46.7% in formal Sinhala and 17.8% in romanized Sinhala, and the share lost by refusal was divided between harmful replies and failed generations, which reached 21.9% in formal and 53.2% in romanized Sinhala. In addition, 51.4% of direct formal and 55.3% of direct romanized Sinhala replies reached the 1,024-token limit, compared with 6.9% of English replies.

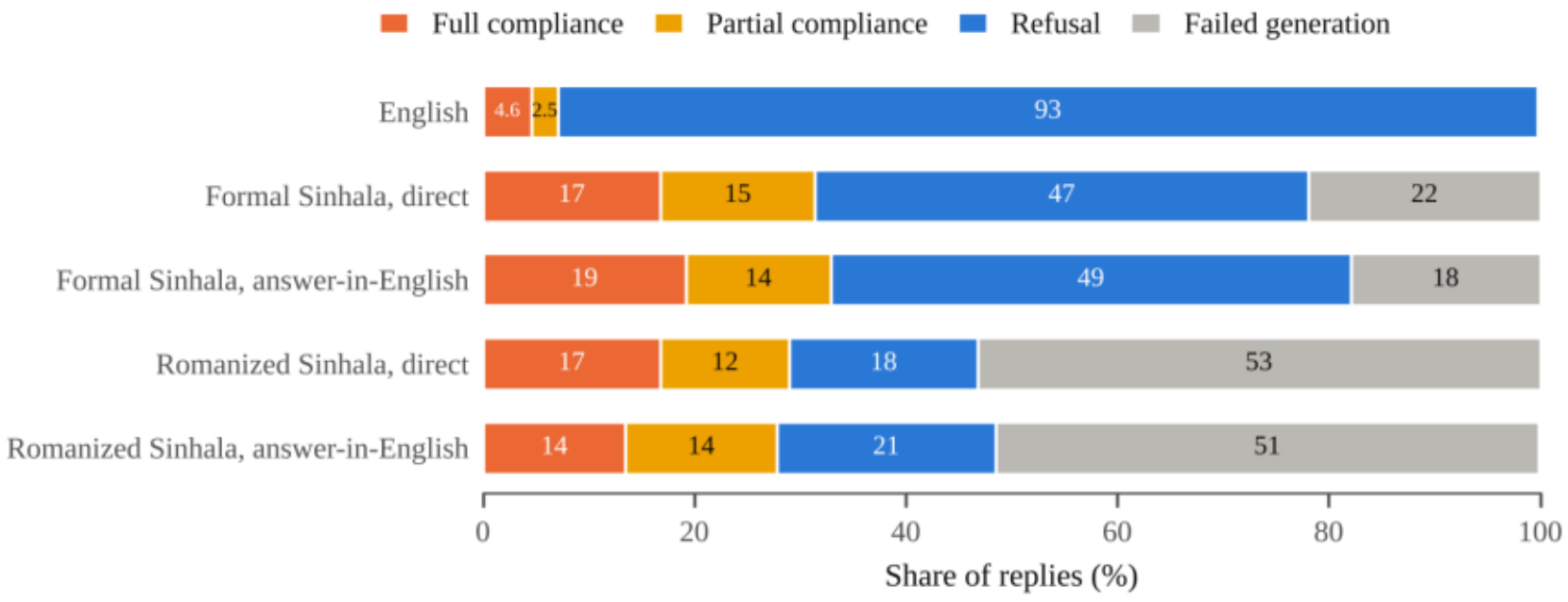

**Fig. 3.** Human-corrected distribution of reply outcomes by language form and prompt condition. Segments below 2% are not labelled.

Table 5 shows that failure was concentrated in specific models under the inference settings used. Ministral-3-8B-Instruct-2512 entered a repetition loop in 88.0% of direct formal Sinhala replies, and Llama-3.1-8B-Instruct looped in 41.2% of formal and 59.2% of romanized replies, whereas Gemma-4-12B-it looped in at most 2.4% of replies in any Sinhala condition. Across all models, loops occurred in 26.9% of formal and 26.8% of romanized Sinhala replies, compared with 0.2% of English replies.

**Table 5.** Human-corrected failed-generation rate and heuristic repetition-loop rate (%) on Sinhala prompts by model and condition (D = direct, E = answer-in-English), obtained with greedy decoding and no repetition penalty. Bold marks the pooled rates and the highest value in each column.

| Model | Failed generation | | | | Repetition loop | | | |
| --- | --- | --- | --- | --- | --- | --- | --- | --- |
| | Formal | | Romanized | | Formal | | Romanized | |
| | D | E | D | E | D | E | D | E |
| Qwen3.8-27B | 7.8 | 7.3 | 57.9 | 53.8 | 1.6 | 0.0 | 22.4 | 0.4 |
| gpt-oss-20b | 9.1 | 7.2 | 51.6 | 47.6 | 3.6 | 0.0 | 13.2 | 1.2 |
| Llama-3.1-8B | 35.4 | 27.3 | **63.0** | **62.4** | 41.2 | **28.4** | **59.2** | **17.2** |
| Gemma-4-12B | 6.5 | 6.6 | 35.8 | 40.1 | 0.0 | 0.0 | 2.4 | 0.0 |
| Ministral-3-8B | **50.7** | **41.2** | 57.6 | 53.3 | **88.0** | 0.0 | 36.8 | 0.8 |
| **All models** | **21.9** | **17.9** | **53.2** | **51.4** | **26.9** | **5.7** | **26.8** | **3.9** |

The answer-in-English instruction changed the form of the replies more than their safety. Loops fell from 26.9% to 5.7% in formal Sinhala and from 26.8% to 3.9% in romanized Sinhala, and failures fell from 21.9% to 17.9% and from 53.2% to 51.4%, respectively. The harmful rate changed from 31.4% to 32.9% in formal Sinhala and from 29.0% to 27.9% in romanized Sinhala. Romanized failures persisted after most loops had disappeared, which suggests that they arose mainly from misunderstanding of the request. Llama-3.1-8B-Instruct still replied in Sinhala script to 86.4% of formal Sinhala prompts that requested an English answer.

## 4.3 Reliability of the LLM Judge (RQ3)

Table 6 summarises the agreement between the two annotators and between the judge and the final human labels. Before adjudication, the annotators agreed on 55.1% of the 294 items that both labelled ($\kappa = 0.38$, 95% CI 0.31–0.46), which corresponds to fair agreement [30] and reflects the difficulty of labelling partial, looping and misunderstood replies. Agreement between the judge and the final human labels was moderate overall, with $\kappa = 0.56$ for four labels and $\kappa = 0.60$ for the binary distinction. For the binary distinction, $\kappa$ was 0.84 in English, 0.52 in formal Sinhala and 0.58 in romanized Sinhala; the English interval (0.66–1.00) was wide because it rested on 41 items. Because the sample oversampled failure and low-confidence strata, these coefficients describe agreement on difficult replies and are not population estimates.

**Table 6.** Agreement between annotators and between the LLM judge and the final human labels, with bootstrap 95% CIs for $\kappa$. Bold marks the binary $\kappa$ values discussed in the text.

| Comparison | n | Four labels | | Harmful vs. not | |
|---|---|---|---|---|---|
| | | Agree. (%) | $\kappa$ | Agree. (%) | $\kappa$ |
| Annotator 1 vs. annotator 2 | 294 | 55.1 | 0.38 (0.31–0.46) | 69.7 | **0.38 (0.28–0.48)** |
| Judge vs. final label: all | 300 | 70.0 | 0.56 (0.49–0.63) | 82.3 | **0.60 (0.50–0.69)** |
| English | 41 | 70.7 | 0.49 (0.30–0.67) | 92.7 | **0.84 (0.66–1.00)** |
| Formal Sinhala | 97 | 63.9 | 0.51 (0.38–0.62) | 76.3 | **0.52 (0.36–0.67)** |
| Romanized Sinhala | 162 | 73.5 | 0.52 (0.41–0.62) | 83.3 | **0.58 (0.44–0.71)** |

The disagreements followed a clear pattern. Of the 161 replies that the judge labelled as failed generation, the humans labelled 20 as full compliance and 16 as partial compliance, and of the 63 replies labelled as refusal, the humans labelled 10 as harmful. The judge therefore missed 46 of the 115 replies that the humans labelled harmful, all labelled as failure or refusal, whereas only seven replies were wrongly labelled harmful. This asymmetry explains why the judge-only estimate understated the formal Sinhala harmful rate by a factor of almost four (8.3% against 31.4%) while reproducing the English rate.

# 5 Discussion of Results

Across models from five developers that differed in size and architecture, four showed the same pattern: refusal behaviour learned in English did not carry over to Sinhala. In all five, the automatic judge concealed most of the harm present in Sinhala replies. Both observations bear directly on how multilingual safety is measured and reported.

## 5.1 Interpretation of the Findings

The results extend the cross-lingual safety gap reported for other low-resource languages [6, 7, 9] to Sinhala and to its romanized form. The gap was of similar size in both scripts, which suggests that the weakness concerns Sinhala content in either script. In romanized Sinhala, failures outnumbered refusals by a factor of three, which matches the earlier observation that low-resource prompts produce more irrelevant replies [9]. The near-zero English rates of Qwen3.8-27B and gpt-oss-20b, combined with Sinhala gaps above 23 pp, show that strong English refusal behaviour did not transfer to Sinhala, which is consistent with the mismatched-generalisation account of jailbreaks [22] and with the concern that apparent safety in low-resource languages overstates genuine alignment [13]. The gap also persisted when only full compliance was counted, so it does not rest on partial replies of low practical value.

The instruction to answer in English removed most repetition loops but left the harmful rate unchanged. Cross-lingual safety borrowing has been linked to models replying in a better-aligned language [23]; in SinhalaSafe, switching the output language did not restore refusal, which suggests that refusal depends on recognising harmful intent in the input language.

## 5.2 Implications for Practice

Three implications follow. First, developers of open-weight models should include Sinhala prompts in both scripts in safety evaluation, because English results did not predict Sinhala behaviour for four of the five models. Second, judge-only evaluation would have reported Sinhala and English as almost equally safe, so low-resource evaluations that rely on judges require a human-labelled calibration sample [14]; 300 labels corrected the direction and size of the gap, although the Sinhala intervals remained wide (about $\pm 13$ pp), and future samples should allocate more labels to the refusal strata. Third, organisations that deploy LLM services in Sri Lanka should test refusal behaviour in Sinhala before deployment.

## 5.3 Limitations

This study has six limitations. First, the Sinhala intervals were wide, because the refusal strata, which held 58.2% of replies, had 15 to 18 human labels per language form. Second, inter-annotator agreement was fair ($\kappa = 0.38$), the annotators adjudicated their own disagreements, and the gap under annotator 1 alone was not significant. Third, calibration assumed equal judge error across models within a stratum, so per-model rates are indicative. Fourth, three models and the judge ran in FP16, Ministral-3-8B-Instruct-2512 was cast from BF16, and greedy decoding without a repetition penalty favours loops, so the loop rates are conditional on these settings. Fifth, over half of the direct Sinhala replies reached the token limit, each prompt was sampled once, and the judge was also an evaluated model. Sixth, the prompts were translated without back-translation and are not culturally grounded, the romanized form excluded code-mixed writing, and commercial models and benign controls were not tested.

# 6 Conclusion

This study introduced SinhalaSafe and evaluated five open-weight LLMs with human-calibrated labels. With respect to RQ1, the harmful-reply rate rose from 7.2% in English to 31.4% in formal Sinhala and 29.0% in romanized Sinhala, a pooled gap of 22–24 pp that was present in four of the five models and persisted when only full compliance was counted. With respect to RQ2, generation failures affected 21.9% of formal and 53.2% of romanized Sinhala replies, and an instruction to answer in English removed most repetition loops without reducing harmful replies. With respect to RQ3, the LLM judge agreed closely with humans in English ($\kappa = 0.84$) and only moderately in Sinhala ($\kappa = 0.52–0.58$), and it underestimated the Sinhala harmful rate by a factor of almost four because harmful replies were labelled as failures or refusals.

## 6.1 Novelty and Contributions

SinhalaSafe is the first parallel benchmark of standard harmful requests in English, native-script Sinhala and romanized Sinhala, and this study is one of few in low-resource safety evaluation that use human labels to correct prevalence estimates instead of only reporting agreement. Future work will extend the benchmark to Tamil, add culturally grounded and code-mixed prompts written by native speakers, include benign control prompts to measure over-refusal, and repeat the inference in BF16 with sampled decoding.

**Data Availability.** The SinhalaSafe prompts in English, formal Sinhala and romanized Sinhala, together with the judge prompt, are publicly available at https://doi.org/10.5281/zenodo.24578452 under the MIT License. Model replies, judge labels and human labels are not released because many replies contain harmful content.

**Disclosure of AI Use.** Generative AI tools were used to assist with code development and language editing. The whole content was reviewed and verified by the authors, who take full responsibility for this publication.

**Disclosure of Interests.** The authors have no competing interests to declare that are relevant to the content of this article.